%% file: spiking-swarm.tex
\documentclass[11pt]{article}
\usepackage[T1]{fontenc}
\usepackage[utf8]{inputenc}
\usepackage{lmodern}
\usepackage{microtype}
\usepackage[margin=1.1in]{geometry}
\usepackage{amsmath}
\usepackage{booktabs}
\usepackage[skip=6pt]{caption}
\usepackage[numbers,sort&compress]{natbib}
\usepackage{xcolor}
\usepackage{graphicx}
\usepackage{pgfplots}
\usepgfplotslibrary{groupplots}
\usetikzlibrary{calc}
\pgfplotsset{compat=1.18}

\ifdefined\darkscheme
  
  \definecolor{first}{HTML}{4A97F0}
  \definecolor{second}{HTML}{F47230}
  \definecolor{third}{HTML}{00B894}
  \definecolor{fourth}{HTML}{9A84F5}
  \definecolor{ink}{HTML}{A3A3A3}
  \definecolor{heading}{HTML}{EDEDED}
  \definecolor{faint}{HTML}{303030}
  \definecolor{rule}{HTML}{6B6B6B}
\else
  
  \definecolor{first}{HTML}{257DE0}
  \definecolor{second}{HTML}{F47230}
  \definecolor{third}{HTML}{00B894}
  \definecolor{fourth}{HTML}{6A4CE2}
  \definecolor{ink}{HTML}{666666}
  \definecolor{heading}{HTML}{000000}
  \definecolor{faint}{HTML}{E8E8E8}
  \definecolor{rule}{HTML}{A3A3A3}
\fi

\pgfplotsset{
  every axis/.append style={
    axis lines=left,
    axis line style={rule, -},
    tick style={rule},
    tick label style={font=\footnotesize, text=ink},
    label style={font=\small, text=ink},
    title style={font=\small, text=heading},
    ymajorgrids,
    grid style={faint},
    legend style={draw=none, fill=none, font=\footnotesize, text=heading, legend cell align=left},
    ymin=0, ymax=105,
  },
}

\usepackage[colorlinks,allcolors=blue!55!black]{hyperref}

\newcommand{\alttext}[1]{}

\title{Fire and Forget:\\ Simulating a Spiking GPT-2 Spread Across Unreliable Volunteers}
\author{Vova Zakharov\\ \small\url{https://vovazakharov.com}}
\date{December 2026}

\begin{document}
\maketitle

\begin{abstract}
  Could a language model too large for any one home computer run on a swarm of
  volunteers, each hosting a bunch of its neurons and exchanging nothing but
  spikes? We test the idea in simulation on GPT-2 small, cut into 720 pieces,
  with machines that die, machines that lie, and messages that get lost.
  With ordinary activations, three copies and 30\% of machines dead, the
  result depends on what the receiver knows. If it adds what it hears and
  divides by three, next-token accuracy falls from 35.3\% to 17.1\%. If we
  tell it which copies survived, averaging them gives 34.1\%. A receiver
  that knows only how loud each neuron used to be can adjust the volume
  locally and reach 33.4\%. In the spiking version, silence can also mean
  that nothing has changed. Losing an increment can throw off a receiver's
  count for good. With three copies and 10\% message loss, sending running
  totals raises accuracy from 12.0\% to 32.2\% on short passages. Copies of
  a neuron then report the same number, so a receiver can keep the newest
  one from any of them and never ask who survived. With 30\% of machines
  dead as well, that gives 30.4\%, the same as averaging a known list of
  survivors. These are simulations of a small model, with no real network
  underneath.
\end{abstract}

\section{Introduction}

A language model can be free to download and still be out of reach, because the
largest open models need more memory than any home computer has. Petals
\citep{borzunov2023} showed one way around this: volunteers each host a run of
consecutive layers, and activations travel along the chain. We look at a finer
division, in which each volunteer hosts a bunch of \emph{neurons}, and ask
whether spiking networks are a good fit for it.

The appeal is that a spiking neuron does not wait for anyone. It sends a click
when it has something to say, and whoever is listening adds the click up. If a
language model ran that way, every machine in the swarm could fire and forget.
The trouble is that a network of volunteers loses messages, that volunteers
leave without saying so, and that some of them may send nonsense or deliberate
lies.

Spiking neurons are modeled on the ones in a brain, and a brain also has to work
with unreliable parts. At individual contacts between
hippocampal neurons, more than half of the arriving impulses fail to produce any
response \citep{allen1994}. People also recover considerably better from damage
that grows slowly than from damage that comes all at once \citep{desmurget2007},
which leaves the rest of the brain time to adjust. A brain has cells to spare,
and it adapts. We try both in a trained network: each piece gets several copies,
and receivers adjust what they hear using local measurements, without labels.

The experiments use GPT-2 small, cut into 720 pieces and run as a simulation on
one computer. Five findings stand out.

\begin{itemize}
  \item \textbf{The divisor matters.} With 30\% of machines dead and three
    copies of everything, only about 3\% of pieces are lost outright. Giving
    each surviving copy a third of the original weight halves accuracy.
    Averaging the survivors recovers most of it.
  \item \textbf{A receiver can do much the same without a list of survivors.}
    A homeostatic rule that restores each neuron's usual loudness gives
    33.4\% accuracy here, close to the 34.1\% with a list. The spiking network
    shows the same pattern. At heavier losses with ordinary activations, the
    rule gives higher average accuracy in our small sample.
  \item \textbf{A lost correction can leave a permanent error.} A late spike
    still counts when it arrives. Losing 10\% of the messages, even with three
    copies of everything, brings accuracy down to 12.0\%.
  \item \textbf{The fix changes what a message says.} If a neuron reports its
    running total (``I am at 14'') instead of an increment (``one more''), each
    newer total that arrives repairs any earlier loss from that copy.
    Losing its last message can still leave the receiver behind.
  \item \textbf{With totals, nobody has to know who is alive.} All copies of
    a neuron report the same number, so a receiver can keep the newest one from
    any of them. With 10\% of messages lost and 30\% of machines dead this
    gives 30.4\% accuracy, level with averaging a known list of survivors and
    above the 28.6\% of homeostasis. The price is trust, since the receiver
    believes whichever copy spoke last.
\end{itemize}

\section{Background and related work}

\paragraph{From ordinary networks to spiking ones.}
There are three common ways to turn a trained network into a spiking one, and
they differ in what a spike stands for.

In the oldest, activity becomes a \emph{firing rate}. An integrate-and-fire
neuron that subtracts its threshold after each spike computes, over a window of
$T$ steps, a rounded and capped ReLU: an activation of 0.73 over ten steps
becomes seven spikes \citep{cao2015,rueckauer2017}. The match is approximate, and
it depends on when spikes arrive, since a neuron that hears $+1$ before $-1$ may
already have fired. \citet{bu2022} name this one of three sources of conversion
error and show how to shrink all of them.

In the second, activity becomes a \emph{signed spike count}. A neuron may send a
negative spike to take an earlier one back. SpikeZIP-TF uses signed spikes
to match a quantized transformer \citep{you2024}. We borrow that idea at
the outputs of attention heads and MLP neurons. Sending only the change in a value, and staying silent when
nothing changes, is also the idea behind delta networks \citep{neil2016} and
sigma-delta networks, whose authors already had asynchronous, distributed networks
in mind \citep{oconnor2017}.

In the third, meaning lies in the \emph{time} of a spike. In the purest version
each neuron fires at most once, and a larger value fires earlier. For ReLU
networks the mapping is exact \citep{stanojevic2022}, and with training it needs
fewer than 0.3 spikes per neuron \citep{stanojevic2024}. LAS lets each time
step count for half as much as the one before. On OPT-66B, its accuracy
rises on some tasks and falls on others \citep{chen2025}. Either way
the receiver must know when a spike was sent, which is hard to ask of strangers'
machines on the public internet.

\paragraph{Models spread over many machines.}
Petals reports 0.83 steps per second for one client at a sequence length of
128, serving BLOOM-176B on 14 GPUs in Europe and North America
\citep{borzunov2023}. Each block of layers is hosted by several
servers, a client that loses one replays its cached inputs to another, and
latency matters more than bandwidth. Parallax also gives each machine a run of
consecutive layers, and plans placement and routes to keep the number of hops
low, because between distant machines the hops can take longer than the
computation \citep{tong2025}. Other systems do not cut the model at all. In
PlanetServe \citep{fang2025} and in the design of \citet{nair2026}, every
machine runs a whole model, and what is decentralized is the choice of which one
answers. Learning@home \citep{ryabinin2020} trains networks on volunteer
hardware.

HALO \citep{zheng2026} is the closest to our setting, because it splits a model
\emph{within} layers across a lossy network. With a quarter of the neuron groups
of a Llama-3.1-8B behind a link that loses 10\% of its packets, accuracy on a
small arithmetic benchmark drops from 71.6\% to 44.4\%. Putting the least
important groups behind that link brings it to 70.0\%. HALO decides where to place the
fragile parts; we ask what the parts can do for themselves. Networks can also be
trained to expect loss: with dropout in training, an image classifier split
between two machines stays accurate when 60\% of the packets between them are
lost \citep{itahara2021}. We leave the weights as they were trained.

\paragraph{Damage and repair.}
Bounds are known on how many neurons a network can lose, or have lying to it,
without learning anything new \citep{elmhamdi2017}. Trained transformers have
slack of their own. A translation model and BERT can lose 20\% and 40\% of their
attention heads with no noticeable harm, provided the least important go first
\citep{michel2019}, and when one attention layer is ablated a later one partly
makes up for it \citep{mcgrath2023}. Our damage is random, so it gets no such
choice. Our repair rules are old ideas. Homeostasis is modeled on
synaptic scaling, in which neurons adjust the strength of their inputs until
their activity returns to its usual level \citep{turrigiano1998}. Oja's work on
learning a principal component \citep{oja1982} inspired our use of covariance
to weight copies. Relearning a layer's output from its surviving
neurons is the least-squares step used in channel pruning \citep{he2017}.

\section{Setup}

The section on the use of AI at the end describes how the experiments were
designed, run and checked.

\paragraph{The model and its pieces.}
We use GPT-2 small \citep{radford2019}: 12 layers, 124 million parameters, and
weights left exactly as published. Each layer is cut into 60 pieces, of 64 MLP
neurons or one attention head, giving 720 pieces in all. One machine holds one
piece. With $k$ copies there are $720k$ machines. By default each copy has
$1/k$ of the original outgoing weight, even after failures. We leave
the embeddings, residual stream, normalization, biases and output layer
intact. We simulate the effect of faults at the inputs to GPT-2's output
projections. One computer still runs the entire model.

\paragraph{What goes wrong.}
Each machine fails independently with the stated probability. We draw
the mask once per run and keep it fixed.
\begin{itemize}
  \item \textbf{Dead machines} send nothing.
  \item \textbf{Lying machines} send their real activity from a different
    position. We shift each 512-token sequence circularly by 37, 74 or 111
    positions according to the copy. The first positions therefore receive
    activity from later in the passage. This is an offline corruption test.
  \item \textbf{Pieces gone for good} have no surviving copy at all.
  \item \textbf{Lost messages} never arrive, and nobody is told. Loss is drawn
    once per copy and message, so a lost message is lost to every receiver. It is
    simulated only in the spiking runs.
\end{itemize}

\paragraph{What the survivors may do.}
As a control, we tell receivers exactly which machines survived. They
average the live copies of each piece. If none survived, they take zero
for an ordinary activation and the resting level for a spiking one. Since
copies share a computation, even a single survivor gives the full value
once its messages arrive. In the spiking runs we use this control at 30\%
dead. We compare it with three repair rules that use unlabelled text.
\begin{itemize}
  \item \textbf{Homeostasis.} Each neuron's receivers know how loud it usually
    is, meaning its mean absolute activity (in the spiking runs, its mean
    distance from rest) on about 3,000 tokens of training text. After damage they
    multiply what they hear by a gain that brings the mean back, in two or three
    rounds. Ordinary activations get three rounds with gains between $1/3$
    and 3. Spiking units get two with gains between $1/2$ and 4. We tune
    these gains on the layered calculation, ignoring packet loss for
    totals and randomly thinning spike counts for leaky increments.
  \item \textbf{Covariance weighting.} On 1,536 training tokens we take
    healthy activations, apply the shifts locally and measure the covariance
    of the three copies of each unit. Starting with equal weights, we
    multiply by this matrix, clip negative entries to zero and normalize
    to unit length, 40 times. We then scale the weights to sum to one
    wherever possible.
  \item \textbf{Relearning.} Each layer keeps statistics of its neurons'
    activity on about 12,000 tokens recorded while healthy. When some
    neurons disappear, the survivors' outgoing weights are refitted, by ridge
    regression, to reproduce what the layer used to say. This needs the
    missing neurons' original outgoing weights as well as the layer's
    matrix of pairwise products. The penalty on changes to the weights
    is 0.03 times the mean diagonal of the surviving submatrix.
\end{itemize}

\paragraph{The spiking version.}
Every MLP neuron and every channel of an attention head's output becomes a
\emph{unit} that communicates in signed spikes. Let $a$ be a unit's activity, $r$
its mean activity on training text, and $\theta$ the size of one spike, set so
that the 99.9th percentile of $|a-r|$ is 15 spikes. A unit that has sent a net
count of $s$ spikes so far compares it with what it now wants to have said, and
sends the difference:
\begin{equation}
  d = \operatorname{clip}\!\left(\operatorname{round}\!\left(\frac{a-r}{\theta} - s\right),\,-B,\,B\right),
  \qquad s \leftarrow s + d .
\end{equation}
Receivers take the unit's activity to be $r + \theta h$, where $h$ is the count
they have heard so far, averaged over all the copies, dead ones included. The
control above departs from this, and so does one rule for running totals, which
we introduce with its results. With $B=1$ this is at most one spike per round. For
bursts we set $B=10^9$, well above the counts observed.

Everyone acts at once. In each round every unit recomputes its activity from
whatever it has heard, including half-finished news from units that have not
settled either, and each message takes one, two or three rounds to arrive,
chosen at random. The simulator stops after four quiet rounds or at a
round limit. The arithmetic inside a machine (softmax, normalization, the GELU) stays
ordinary. In the spiking runs each text opens with the same end-of-text token,
whose activity is a constant and is wired in rather than sent. With it, the
healthy model itself scores 35.6\% where it otherwise scores 35.3\%.

With reliable delivery, no leak and exact arithmetic, a fixed input has
a unique nearest spike count unless it lies exactly halfway between two.
Away from such ties, repeated corrections reach that count. The first
attention block has fixed inputs. Once all its corrections arrive, the
first MLP has fixed inputs too, and so on up the network. Given enough
rounds, this gives the same answer as computing the quantized model layer
by layer. We use that shortcut on longer samples. At a tie the history
can matter even in exact arithmetic. If the target is half a spike, the
code rounds both $+0.5$ and $-0.5$ to zero, so either zero or one spike
can stand.

\paragraph{Measurement.}
We use the beginning of the raw WikiText-2 test split \citep{merity2016}.
We measure how often the model's top guess is the actual next token
(\emph{correct}), how often it is
the guess the healthy model makes (\emph{agreement}), and perplexity.
The longer tests score the same six blocks of 512 tokens, or 3,066
predictions per draw. The timed runs use two blocks of 160 tokens,
or 318 predictions. We skip the prediction from the opening end-of-text
token. Each seed selects a different pair of short blocks, reused across
conditions. The single-spike run uses only the first pair.

Tables give means and sample standard deviations across draws. On the
short runs the spread includes variation in the text as well as the
failures and delays. Adjacent predictions share context. These spreads
cannot tell us how precisely we have estimated accuracy on unseen text.

\section{Results}

\subsection{How many copies can the receiver hear?}

\begin{table}[t]
  \centering
  \small
  \caption{Damage and repair with ordinary activations, on 3,066 predicted
    tokens. Mean \textpm{} standard deviation over random draws of which machines
    are hit.}
  \label{tab:ordinary}
  \begin{tabular}{lrrrr}
    \toprule
    & Correct (\%) & Agreement (\%) & Perplexity & Draws \\
    \midrule
    Healthy & 35.3 & 100.0 & 35.9 & 1 \\
\addlinespace \multicolumn{5}{l}{\emph{10\% of machines dead}} \\
One copy & 28.0~\textpm~1.1 & 52.1~\textpm~2.3 & 77.4~\textpm~3.4 & 3 \\
One copy, homeostasis & 27.1~\textpm~0.9 & 52.2~\textpm~1.8 & 75.3~\textpm~5.2 & 3 \\
Three copies, divide by three & 32.6~\textpm~1.1 & 71.6~\textpm~2.6 & 44.9~\textpm~2.5 & 3 \\
Three copies, homeostasis & 35.3~\textpm~0.4 & 91.5~\textpm~1.7 & 36.6~\textpm~0.4 & 3 \\
Three copies, average survivors & 35.3~\textpm~0.0 & 98.4~\textpm~2.8 & 36.0~\textpm~0.2 & 3 \\
\addlinespace \multicolumn{5}{l}{\emph{30\% of machines dead}} \\
One copy & 5.8~\textpm~1.8 & 11.0~\textpm~3.3 & 2808.8~\textpm~2223.3 & 5 \\
One copy, homeostasis & 7.4~\textpm~2.0 & 14.4~\textpm~3.4 & 1572.7~\textpm~1430.1 & 5 \\
Three copies, divide by three & 17.1~\textpm~6.2 & 30.1~\textpm~12.1 & 693.9~\textpm~675.0 & 5 \\
Three copies, homeostasis & 33.4~\textpm~0.6 & 76.8~\textpm~2.2 & 42.0~\textpm~1.9 & 5 \\
Three copies, average survivors & 34.1~\textpm~0.8 & 78.5~\textpm~3.1 & 40.6~\textpm~2.1 & 5 \\
\addlinespace \multicolumn{5}{l}{\emph{10\% of machines lying}} \\
One copy & 22.0~\textpm~5.9 & 40.5~\textpm~13.1 & 166.7~\textpm~112.8 & 5 \\
Three copies & 30.2~\textpm~4.0 & 60.5~\textpm~13.2 & 67.9~\textpm~32.9 & 5 \\
Three copies, covariance weights & 33.7~\textpm~1.8 & 78.6~\textpm~9.9 & 42.9~\textpm~9.1 & 5 \\
\addlinespace \multicolumn{5}{l}{\emph{30\% of machines lying}} \\
One copy & 6.2~\textpm~2.7 & 10.4~\textpm~3.4 & 1284.7~\textpm~493.2 & 5 \\
Three copies & 12.8~\textpm~3.8 & 20.5~\textpm~6.0 & 432.5~\textpm~142.9 & 5 \\
Three copies, covariance weights & 21.4~\textpm~4.5 & 38.6~\textpm~10.2 & 156.6~\textpm~71.7 & 5 \\
\addlinespace \multicolumn{5}{l}{\emph{10\% of pieces gone for good}} \\
One copy & 23.7~\textpm~6.5 & 43.7~\textpm~12.5 & 165.2~\textpm~166.2 & 5 \\
One copy, layers relearn & 33.9~\textpm~0.6 & 76.2~\textpm~2.8 & 40.7~\textpm~1.7 & 5 \\
\addlinespace \multicolumn{5}{l}{\emph{30\% of pieces gone for good}} \\
One copy & 5.8~\textpm~1.8 & 11.0~\textpm~3.3 & 2808.8~\textpm~2223.3 & 5 \\
One copy, layers relearn & 28.6~\textpm~1.5 & 55.0~\textpm~3.1 & 63.3~\textpm~5.9 & 5 \\

    \bottomrule
  \end{tabular}
\end{table}

\begin{figure}[t]
  \centering
  \input{plots/sweep}
  \alttext{Two line charts of the share of machines dead, from 0 to 50 percent,
    against correct next tokens on the left and agreement with the healthy model
    on the right. With three copies, averaging survivors and homeostasis give
    similar accuracy through 30 percent dead. At 40 and 50 percent,
    homeostasis scores higher. Dividing by three falls off much earlier.}
  \caption{Accuracy and agreement as more machines die. Averaging survivors
    assumes their identities are known. The other curves need no such list.
    Means over five draws at 30\% and three at the other nonzero rates.}
  \label{fig:sweep}
\end{figure}
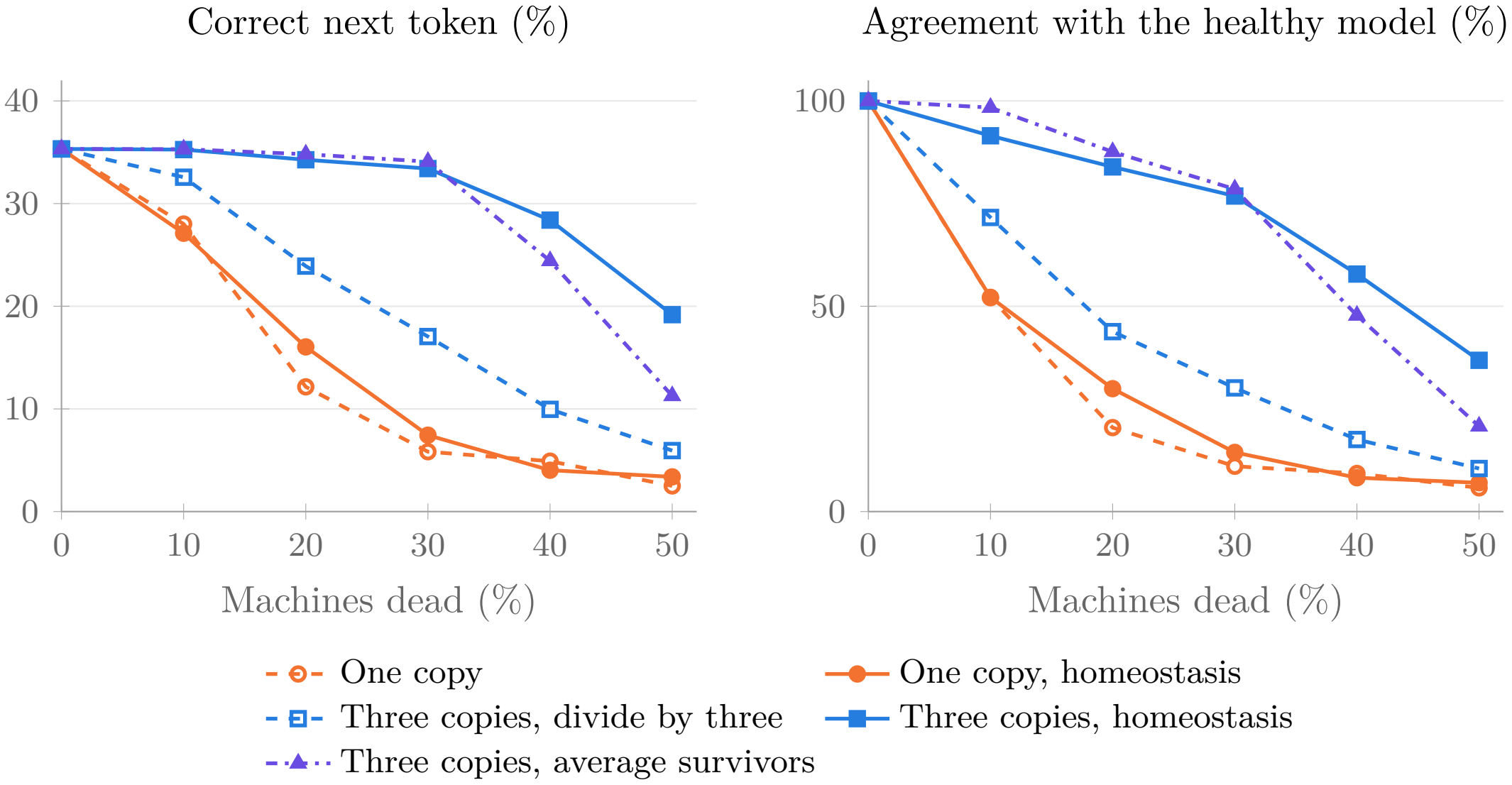

Table~\ref{tab:ordinary} gives the results with ordinary activations, and
Figure~\ref{fig:sweep} shows how they change with the share of dead machines.
With one copy of everything, losing 30\% of machines all but destroys the model.
With three copies the chance of losing a whole piece is only
$0.3^3 = 0.027$. Yet a receiver that divides by three hears some neurons
at full volume, some at two thirds and some at a third. Accuracy falls
from 35.3\% to 17.1\%.

The same five draws give 34.1\% when receivers average just the survivors.
That leaves exactly the same pieces missing. Much of the damage at this
failure rate comes from turning down the pieces that remain. With ordinary
activations the list need not come from outside. Every live copy sends a
value for every token, so a receiver can average the ones that arrive, once
it has decided to stop waiting. A spiking unit may have nothing to say, and
then its silence tells the receiver nothing.

Homeostasis gives 33.4\% without a list of survivors. It needs a record of
usual activity and a chance to recalibrate after damage. At 50\% dead,
the mean over three draws is 19.2\% with homeostasis and 11.3\% when
averaging survivors. Both are well below the healthy model. A missing
piece stays silent at any gain.

\subsection{Lying machines}

Three copies already blunt a lie, since two honest copies dilute it.
Weighting copies by how they vary together does better here. With 10\% of
machines sending shifted activity, it raises accuracy from 30.2\% to
33.7\% and agreement from 60.5\% to 78.6\%. At 30\% the rule still helps
but accuracy reaches only 21.4\%. By then two or three copies lie for
about a fifth of the pieces. The shifts can carry future information,
so these scores cannot tell us how well the rule handles delayed messages
during generation.

\subsection{Pieces gone for good}

When no copy survives, there is nothing left to turn up. The rest of the layer
can still learn to say what the missing neurons used to say. After losing 30\%
of its pieces for good, the model recovers from 5.8\% accuracy to 28.6\% through one regression step per layer, using statistics gathered while it
was healthy. No layer is told about the others, and no error signal passes
between them.

\subsection{Spikes at rest}

\begin{table}[t]
  \centering
  \small
  \caption{The spiking network once every message has arrived, on 3,066
    predicted tokens. With machines dead, every piece has three copies.}
  \label{tab:settled}
  \begin{tabular}{lrrr}
    \toprule
    & Correct (\%) & Agreement (\%) & Draws \\
    \midrule
    Healthy, ordinary numbers & 35.6 & 100.0 & 1 \\
Spikes, all machines up & 35.3 & 87.1 & 1 \\
Spikes, 30\% dead, divide by three & 23.2~\textpm~1.1 & 38.6~\textpm~2.4 & 5 \\
Spikes, 30\% dead, homeostasis & 33.8~\textpm~0.8 & 75.3~\textpm~1.8 & 5 \\
Spikes, 30\% dead, average survivors & 34.3~\textpm~0.7 & 77.5~\textpm~2.1 & 5 \\

    \bottomrule
  \end{tabular}
\end{table}

We varied the number of spikes assigned to the calibration percentile.
It sets the size of a spike and leaves larger counts possible. On a
320-token sample, 7 gives 28.6\% correct and 61.3\% agreement, 15 gives
34.6\% and 88.7\%, and 31 gives 35.2\% and 90.9\%. On the larger sample
the setting of 15 comes within 0.3 percentage points of ordinary accuracy
(Table~\ref{tab:settled}) and picks the same token 87\% of the time.

Dead machines hurt the spiking network somewhat less than the ordinary one. A
dead machine sends no spikes, and in this code silence means ``at my usual
level,'' while a missing ordinary activation reads as zero. Homeostasis
repairs both to about the same point. Averaging the known survivors gives
34.3\% correct, against 33.8\% with homeostasis, and agrees with the healthy
model a little more often on each of the five masks.

\subsection{Spikes in flight}

\begin{table}[t]
  \centering
  \small
  \caption{The spiking network with messages in flight, delayed at random by one
    to three rounds, on 318 predictions per draw. Messages are counted per
    unit and input token before copying or dropping. The first three draws
    use the same text across conditions with at least three draws. Runs are
    cut off after 100 rounds, or 400 for one spike per round.}
  \label{tab:swarms}
  \setlength{\tabcolsep}{3.4pt}
  \begin{tabular}{lrrrrr}
    \toprule
    & Correct (\%) & Agreement (\%) & Rounds & Messages & Draws \\
    \midrule
    Healthy, ordinary numbers & 32.6~\textpm~2.1 & 100.0 & -- & -- & 5 \\
\addlinespace \multicolumn{6}{l}{\emph{Nothing lost}} \\
One spike per round & 34.3 & 86.5 & 400 & 47.7 & 1 \\
Bursts & 32.7~\textpm~2.1 & 87.8~\textpm~1.0 & 74 & 14.0~\textpm~0.1 & 3 \\
\addlinespace \multicolumn{6}{l}{\emph{10\% of messages lost}} \\
One copy, increments & 1.5~\textpm~0.4 & 3.4~\textpm~1.5 & 74 & 11.7~\textpm~0.1 & 5 \\
Three copies, increments & 12.0~\textpm~2.1 & 22.5~\textpm~2.1 & 74 & 9.8~\textpm~0.1 & 5 \\
Three copies, increments, leak, homeostasis & 24.5~\textpm~5.2 & 55.5~\textpm~4.8 & 100 & 36.6~\textpm~0.2 & 3 \\
Three copies, running totals & 32.2~\textpm~3.0 & 83.1~\textpm~4.1 & 74 & 10.1~\textpm~0.1 & 5 \\
Three copies, newest total from any copy & 32.1~\textpm~3.6 & 87.3~\textpm~1.7 & 73 & 11.6~\textpm~0.1 & 5 \\
\addlinespace \multicolumn{6}{l}{\emph{10\% of messages lost, 30\% of machines dead, three copies, running totals}} \\
Divide by three & 20.6~\textpm~2.8 & 37.9~\textpm~4.5 & 74 & 8.0~\textpm~0.3 & 5 \\
Homeostasis & 28.6~\textpm~1.8 & 70.3~\textpm~4.8 & 74 & 10.7~\textpm~0.1 & 5 \\
Average survivors & 30.4~\textpm~2.0 & 72.3~\textpm~4.9 & 74 & 10.8~\textpm~0.1 & 5 \\
Newest total from any copy & 30.4~\textpm~1.9 & 72.8~\textpm~4.6 & 74 & 12.2~\textpm~0.1 & 5 \\

    \bottomrule
  \end{tabular}
\end{table}

\begin{figure}[t]
  \centering
  \input{plots/course}
  \alttext{A line chart of agreement with the healthy model over 100 rounds, for four
    configurations. With nothing lost it climbs to just under 90 percent and stops
    there. With 10 percent of messages lost, running totals end a few points lower,
    increments with a leak and homeostasis end just above half, and plain increments end
    near a quarter.}
  \caption{Agreement with the healthy model round by round, averaged over draws.
    Every configuration that loses messages has three copies.}
  \label{fig:course}
\end{figure}
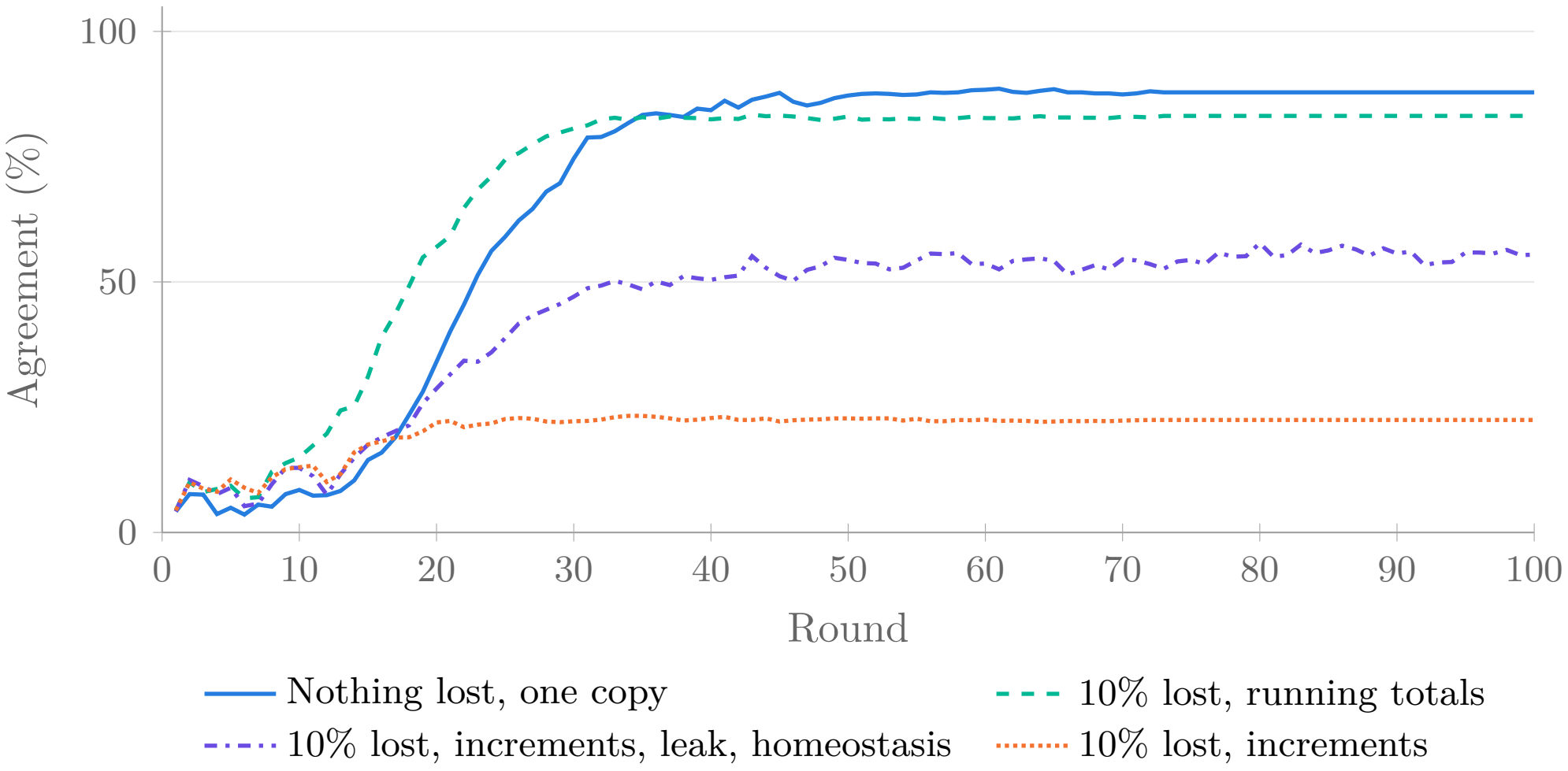

\paragraph{Without loss.}
With one spike per round, the network reaches the cutoff still talking.
In round 400 it sends some 670,000 spikes,
and it has sent 47.7 spikes per unit and token for a net count of 1.7
in absolute value. A few units have unusually far to go. One first-layer
MLP neuron needs 627 spikes in the layered calculation. Reaching that
count one spike at a time would take at least 627 rounds.

Letting a message carry a burst fixes this. The network falls silent after 74
rounds. The last message leaves in round 70. This is the upper bound for
unlimited bursts in this network, with the first update in round one
and at most three rounds for each of the 23 hops between groups.

On a 47-token passage the final logits match the layer-by-layer calculation
exactly in one run. We also tested sensitivity to rounding on the first
320 tokens. Adding random noise to the resting levels, with standard
deviations from a ten-millionth to a hundred-thousandth of a spike, gave
86.5\% to 89.6\% agreement with the healthy model across nine layered runs.
This tests sensitivity to the thresholds. A direct test of order would
hold them fixed and change only the delivery schedule.

\paragraph{With loss.}
With increments and 10\% message loss, accuracy falls to 12.0\% with
three copies and to 1.5\% with a single copy. A unit speaks early, on
incomplete information, and may take a spike back later.
When a take-back is lost, the premature claim stays in the receiver's count
for the rest of the run. Errors that would cancel in a lossless network
accumulate.

We tried letting both ends forget 5\% of their counts per round, together
with homeostasis. Old errors fade, but a leaky count has to be topped up.
The network is still sending at the cutoff, has sent nearly four times as
many messages as plain increments, and agrees with the healthy model
55.5\% of the time. This run cannot separate the effects of the two changes.

The remedy that works is to change the message. A unit that would have said ``one
more'' says ``I am at 14,'' and receivers keep the latest total they heard from
each copy, using the sending round to discard older updates. A later total
repairs a loss if it gets through. With 10\% of messages lost, three copies
give 32.2\% accuracy and 83.1\% agreement. With 30\% of machines
dead as well, dividing by three leaves 20.6\%. Homeostasis brings that to
28.6\%, and averaging the known survivors to 30.4\%, where the healthy model
has 32.6\% (Table~\ref{tab:swarms}, Figure~\ref{fig:course}). Knowing the
survivors does better than homeostasis on each of the five draws, by 2 to 10
predictions out of 318.

The receiver can do without both. Every copy of a neuron reports the same
total, so there is no need to average them. It can keep one record per neuron
and overwrite it with the newest total from any copy. A dead copy then takes
nothing away, and an update is missed only if every living copy's message is
lost. On the same five draws this gives 30.4\% accuracy and 72.8\% agreement,
about the same as averaging the known survivors. With no machines dead it
raises agreement from 83.1\% to 87.3\%, close to the 87.8\% of bursts with
nothing lost.

This rule believes whoever spoke last, so a single lying copy could mislead it.
It also relies on the copies agreeing, which in this simulation they always do.

\section{Discussion}

\paragraph{What is left of the spike.}
If a packet already has a fixed-width field large enough for a count, 14
costs as much to send as 1. A running total does have another cost. The
receiver must tell which update is newer and remember the last value and
timestamp, for each copy or, if it takes the newest from any of them, for each
neuron. This echoes the distinction between sending
operations and sending state in replicated systems \citep{shapiro2011}.
Systems that share a language model's cache index between
machines face the same choice. PlanetServe broadcasts only the changes, to save
traffic \citep{fang2025}, and \citet{nair2026} broadcast a full snapshot every
time, so the next broadcast can repair a missed one.

Two properties of spiking networks survived the translation. Units act
on partial information and speak only when their counts change. The
biological analogy has limits. \citet{beniaguev2021} used artificial
networks five to eight layers deep to imitate one detailed model of a
cortical neuron.

\paragraph{What it costs.}
Three copies mean three times the machines. A lossless burst run already
produces about 14 updates per unit and token before replication, where a
layered pass could send one value. The simulator counts changes even in
pieces with no surviving copy. It does not count how many recipients need
each update, how many updates fit in a packet, or the cost of deciding
that a token is ready to emit.

As an illustration, suppose a large
model has 100 layers, each needs two to four trips across the network, and a
trip takes 40~ms. Then one token takes 8 to 16 seconds, and a 500-token answer
one to two hours. Giving each volunteer whole layers, as Petals and Parallax do,
could avoid many of those trips. We have no measurements of latency or
throughput on a real network.

\paragraph{Comparison with brains.}
The parallel is an analogy, and a loose one. Synaptic scaling is a real
mechanism, but our version is a single number per neuron, adjusted while the rest
of the network holds still. The gap between losing neurons before and after the
others have adapted does echo the difference between a slow-growing tumor and a
stroke. In our case the reason is plain, since a layer can relearn only what it
has a record of.

\paragraph{Whether it could be switched off.}
The simulation assumes that several components always work, including the
output layer, and it leaves open who could pause the system. But the
homeostatic rule cannot tell a machine that crashed from a machine that
somebody unplugged on purpose. It compensates for both alike, and a receiver
that takes the newest total from any copy need not notice either.

Our simulated swarm is easy to stop. A sufficiently advanced real one might
become virtually unstoppable, in the literal sense. No single machine would hold
the switch, and the remaining ones would make up for those that left. That could
pose threats of many kinds, beginning with a harmful model that nobody is able
to withdraw.

\section{Limitations}

GPT-2 small is a tiny model from 2019, and a passage of WikiText is not a
conversation. Nothing here shows that the results carry over to large models.

The swarm is simulated. Rounds are synchronized, delays are at most three
rounds and the simulator can see when the whole network goes quiet. It
samples packet loss per update and copy. The generators for machine
failures and deliveries start at the same seed, so their initial random
draws overlap. Real loss can come in bursts, and volunteers can fail
together when a provider goes down.

The three copies of a neuron share one computed activity, so they hear the same
incoming messages and disagree only in what they send. Real copies would each
miss different messages and drift apart. Taking the newest total from any copy
depends on this most, because a receiver would then be jumping between copies
that disagree.

Plasticity runs before the test, on the network's own healthy record, and then
stops. We did not test it while the network is answering, and we did not test a
steady stream of machines leaving and joining. Relearning happens in a single
step from statistics recorded in advance.

The lying machines send shifted values. We tested neither collusion nor
deliberately chosen values. Two copies sending the same wrong answer
could look reliable to a rule that trusts agreement. A receiver that takes
the newest total from any copy needs only one liar to go wrong, and we did
not test it with any. Bounds for networks
with malicious neurons depend on assumptions about how large a signal a
neuron can send \citep{elmhamdi2017}.

On the short passages, similar accuracy can hide different answers.
Agreement makes this visible. A handful of draws cannot establish that
two methods with similar scores perform equally well.

\section{Further work}

\paragraph{Can a receiver tell silence from failure?}
Taking the newest total from any copy avoids the question while the copies
agree. Once they drift apart, averaging may be safer, and an average needs to
know who is in it. A copy that sends no updates may have died, or its
neurons may be exactly where the receiver thinks they are. Give each copy its
own history, let each machine send an occasional heartbeat, and vary how long
the receiver waits before dropping it from the average. Compare that estimate
with the true survivor count, with homeostasis and with the newest total from
any copy, on the same failures. Count
false alarms, extra bytes and the predictions lost while the receiver
changes its mind.

\paragraph{What if the last correction goes missing?}
Let each receiver lose different packets. Drop the last update a unit
sends, so that it has nothing more to say. Compare increments, running totals
and an occasional repeat of the total at the same byte budget. Measure
how many receivers still hold the wrong count when a token is due.

\paragraph{Does repair hold up during generation?}
Feed a late machine only earlier tokens and let copies keep separate
histories. First score the same held-out passages under each rule,
varying the passage, failure mask and delivery schedule independently.
Report paired differences with uncertainty across passages and masks.
Then let the model generate from its own answers while machines come and
go and the repair rule keeps running. Measure how long recovery takes.
After the first different word the two models are reading different texts,
so ask the healthy one for its guess after the text the damaged one has
written, and count how often they differ.

\paragraph{When is a smaller piece worth the traffic?}
Run the same model on the same machines with whole layers and with
smaller pieces. Under a fixed memory budget, measure bytes per generated
token and time to the next token, including the slowest requests. Try
a larger model only once we know what limits the smaller one.

\section*{Code and data}

Everything behind this paper is in one
\href{https://github.com/vzakharov/vovazakharov.com/tree/main/research/spiking-swarm}{public directory}.
Its \path{code} folder contains the scripts, instructions, dependency versions
and logged results, and running \texttt{python report.py} there rebuilds the
table rows and plot data. The paper itself starts at \path{paper.tex}.

\section*{Use of AI}

This work was done in conversation with Claude Opus 5.6, an AI model made by
Anthropic, used through its coding agent, Claude Code. The idea of a
volunteer-hosted spiking model, and of relying on copies and plasticity, is the
author's. Claude chose the failures to simulate and the repair rules, proposed
bursts and running totals, wrote and ran the original simulations, drew the
figures, searched the literature, and drafted the text, which the author
directed and commented on.

The draft was then reviewed in a second conversation, with OpenAI's GPT-6.3
Astra, used through its coding agent, Codex. It repeated selected experiments,
checked the analysis and some of the sources, corrected claims, and drafted the
further work section. It also ran the comparison with averaged survivors, which
Claude had proposed, for ordinary activations. Claude ran it for spikes and
edited the new section.

The author then went through the text and the code in rounds of line comments on
a \href{https://github.com/vzakharov/vovazakharov.com/pull/316}{pull request},
and Claude answered each comment and made the changes. Among other things, the
comments had the introduction explain why brains come up at all, reworked the
passage on switching the swarm off more than once, and asked for this record of
the review. The rule that takes the newest total from any copy came last. A
separate instance of Claude proposed and tried it while checking the finished
draft, and the author had it added.

\href{https://github.com/vzakharov/vovazakharov.com/tree/main/research/spiking-swarm/transcripts}{Transcripts}
of both conversations are published with the code. They leave out tool logs and
the models' private reasoning, and Claude's stops before that last addition.

The numbers in the tables and plots are written by a script from the logged
results, so none was typed by hand there. The checks by either model cover only
part of the work, and no other person has reviewed it. An AI model cannot answer
for a paper, so both are credited here and not listed as authors, and
responsibility for the contents is the author's.

\bibliographystyle{unsrtnat}
\setlength{\bibsep}{3pt}

\end{document}

%% file: plots/sweep.tex
\begin{tikzpicture}
  \begin{groupplot}[
    group style={group size=2 by 1, horizontal sep=1.6cm},
    width=7.5cm, height=5.6cm,
    xlabel={Machines dead (\%)}, xmin=0, xmax=52, xtick={0,10,...,50},
    every axis plot/.append style={line width=1pt, mark size=1.8pt},
  ]
    \nextgroupplot[title={Correct next token (\%)}, ymax=42]
    \addplot[second, dashed, mark=o, mark options=solid] table[x=share, y=right10] {generated/sweep.dat};
    \addplot[second, mark=*] table[x=share, y=right11] {generated/sweep.dat};
    \addplot[first, dashed, mark=square, mark options=solid] table[x=share, y=right30] {generated/sweep.dat};
    \addplot[first, mark=square*] table[x=share, y=right31] {generated/sweep.dat};
    \addplot[fourth, dash dot, mark=triangle*, mark options=solid] table[x=share, y=right3live] {generated/sweep.dat};
    \nextgroupplot[
      title={Agreement with the healthy model (\%)},
      legend to name=sweeplegend, legend columns=2,
    ]
    \addplot[second, dashed, mark=o, mark options=solid] table[x=share, y=same10] {generated/sweep.dat};
    \addplot[second, mark=*] table[x=share, y=same11] {generated/sweep.dat};
    \addplot[first, dashed, mark=square, mark options=solid] table[x=share, y=same30] {generated/sweep.dat};
    \addplot[first, mark=square*] table[x=share, y=same31] {generated/sweep.dat};
    \addplot[fourth, dash dot, mark=triangle*, mark options=solid] table[x=share, y=same3live] {generated/sweep.dat};
    \legend{One copy, {One copy, homeostasis}, {Three copies, divide by three}, {Three copies, homeostasis}, {Three copies, average survivors}}
  \end{groupplot}
  \path ($(group c1r1.south west)!0.5!(group c2r1.south east)$)
    node[below=1.1cm] {\pgfplotslegendfromname{sweeplegend}};
\end{tikzpicture}

%% file: plots/course.tex
\begin{tikzpicture}
  \begin{axis}[
    width=13.1cm, height=6cm,
    xlabel={Round}, ylabel={Agreement (\%)},
    xmin=0, xmax=100, clip=false,
    every axis plot/.append style={line width=1pt, no marks},
    legend style={at={(0.5,-0.24)}, anchor=north, /tikz/every even column/.append style={column sep=8pt}},
    legend columns=2,
  ]
    \addplot[first] table[x=round, y=free] {generated/course.dat};
    \addplot[third, dashed] table[x=round, y=totals] {generated/course.dat};
    \addplot[fourth, dash dot] table[x=round, y=leak] {generated/course.dat};
    \addplot[second, densely dotted] table[x=round, y=steps] {generated/course.dat};
    \legend{{Nothing lost, one copy}, {10\% lost, running totals}, {10\% lost, increments, leak, homeostasis}, {10\% lost, increments}}
  \end{axis}
\end{tikzpicture}